\documentclass[twoside,11pt]{article}

\PassOptionsToPackage{sort&compress}{natbib}
\let\origbibliographystyle\bibliographystyle
\renewcommand{\bibliographystyle}[1]{}
\usepackage[preprint]{jmlr2e}
\let\bibliographystyle\origbibliographystyle
\usepackage{amsmath}
\usepackage{lastpage}

\setcitestyle{numbers,square}

\jmlrheading{}{2026}{1-\pageref{LastPage}}{}{}{}{Kazuteru Miyazaki, Naoki Kodama, and Taku Harada}
\ShortHeadings{Inheriting the Rationality of Profit Sharing}{Miyazaki, Kodama, and Harada}
\firstpageno{1}

\newtheorem{thm}{Theorem}
\newtheorem{lem}{Lemma}
\newtheorem{defn}{Definition}
\newenvironment{basicthm}[1][]{\par\medskip\noindent{\bf Basic Theorem}\ifx\relax#1\relax\else\ {\bf(#1)}\fi{\bf.}\ \itshape}{\par\medskip}
\newenvironment{exampleun}[1][]{\par\medskip\noindent{\bf Example}\ifx\relax#1\relax\else\ {\bf(#1)}\fi{\bf.}\ }{\par\medskip}

\newcommand{\Cr}{C_D}
\newcommand{\pid}{\pi_D}
\newcommand{\Ind}{\mathbf{1}}
\DeclareMathOperator*{\argmax}{arg\,max}

\begin{document}

% Fix the order of the bibliography to the numbering [1]-[25] (former [3] merged into the 2010 chapter in cl18).
\nocite{ref01_miyazaki1994,ref02_miyazaki1999,ref04_miyazaki2017,%
ref05_sutton1988,ref06_watkins1992,ref07_peters2007,ref08_peng2019,ref09_arjona2019,%
ref10_chen2021,ref11_brandfonbrener2022,ref12_strupl2022,ref13_pignatelli2024,%
ref14_parthasarathi2025,ref15_shao2024,ref16_grefenstette1988,ref17_williams1992,%
ref18_sutton2018,ref19_zelikman2022,ref20_gulcehre2023,ref21_yuan2023,%
ref22_schmidhuber2019,ref23_kumar2019,ref24_miyazaki2010,ref25_kodama2026,ref26_kodama_ojcsys,ref26_kawai2005,ref27_matsui2008}

\title{Inheriting the Rationality of Profit Sharing in Policy Extraction: Preservation Conditions and Implications for Geometrically Decaying Credit Assignment}

\author{\name Kazuteru Miyazaki (corresponding author) \email k.miyazaki@bunkyo.ac.jp \\
       \addr Professor, Faculty of Information and Communications\\
       Bunkyo University\\
       Kanagawa, Japan
       \AND
       \name Naoki Kodama \email nkodama@rs.tus.ac.jp \\
       \addr Department of Information Science and Technology\\
       Tokyo University of Science\\
       Chiba, Japan
       \AND
       \name Taku Harada \email harada@rs.tus.ac.jp \\
       \addr Department of Information Science and Technology\\
       Tokyo University of Science\\
       Chiba, Japan}

\editor{}

\maketitle

\begin{abstract}%
This paper generalizes the scope of the Rationality Theorem of Profit Sharing (PS) by separating credit assignment from policy extraction. We define policy extraction methods that preserve the set of maximum-credit rules as the set of maximum-probability rules at every known sensory input, and show that, under the assumptions of the original theorem, such methods inherit Local Rationality and Global Rationality, including the necessity and sufficiency of the original rationality condition. Methods that preserve the strict order of credits in the selection probabilities form an important subclass. We present proportional selection, softmax selection, and weighted maximum likelihood estimation as examples of this subclass, and greedy and $\varepsilon$-greedy selection with uniform tie-breaking as maximum-rule-set-preserving methods that are not necessarily strictly credit-order preserving. We derive sufficient conditions for preserving rationality under function approximation.
For the geometrically decaying reinforcement function $f_j=f_0\gamma^j$, we confirm that the original rationality condition holds for every finite episode length if and only if $\gamma\le 1/(L+1)$. We give a counterexample with $\gamma=0.99$ for nonnegative credit assignment and discuss implications for recent language models. We also show that proportional selection is invariant to a common scaling of credits, whereas the probability gap of softmax selection with a fixed temperature shrinks.
\end{abstract}


% ===========================================================================
\section{Introduction}\label{sec:intro}

How to assign a reward to the sequence of actions that led to it is a fundamental problem in reinforcement learning. Profit Sharing (PS) reinforces the experienced sequence as a whole when a reward is obtained. \citet{ref01_miyazaki1994} derived rationality conditions for the suppression of ineffective rules and for the acquisition of rewardful plans. Rationality is not optimality; it is a guarantee concerning the acquisition of reward.

Methods that learn policies directly from experienced sequences have recently been studied extensively. In this paper, we separate credit assignment from policy extraction and identify a class of learning methods to which the original Rationality Theorem applies without modification.

Credit assignment has also attracted attention in reinforcement-learning-based fine-tuning of large language models (LLMs). Updates based on outcome rewards in GRPO~\citep{ref15_shao2024} and GRPO-$\lambda$~\citep{ref14_parthasarathi2025}, which introduces eligibility traces, are related work. In addition, the maximum likelihood component that uses successful sequences in rejection-sampling fine-tuning (RFT), STaR, and ReST~\citep{ref19_zelikman2022,ref20_gulcehre2023,ref21_yuan2023} can be regarded as a special case of nonnegative weighted maximum likelihood estimation. We do not identify these methods as a whole with PS; rather, we examine the guarantees that hold when nonnegative temporal credit assignment and policy extraction that preserves the maximum-credit rules can be separated.

The contributions of this paper are as follows. (i) We separate credit assignment from policy extraction and show that policy extraction methods satisfying Maximum-Rule-Set Preservation inherit the local and global guarantees of the original Rationality Theorem, including the necessity and sufficiency of the original rationality condition (Sections~\ref{sec:local} and~\ref{sec:global}). Strict Credit-Order Preservation is a sufficient condition for Maximum-Rule-Set Preservation and, in addition, preserves every credit-order-based property. (ii) We place proportional selection, softmax selection, weighted maximum likelihood estimation, and greedy selection within this framework and give sufficient conditions under function approximation (Sections~\ref{sec:methods} and~\ref{sec:approx}). (iii) For geometrically decaying reinforcement functions, we make the rationality condition explicit as a relation between the decay rate and the number of competing rules, construct a counterexample showing that a decay rate of $\gamma=0.99$ violates the condition, and show that the required approximation accuracy differs among policy extraction methods (Section~\ref{sec:geometric}).

% ===========================================================================
\section{Related Work}\label{sec:related}

\emph{Distinction from prior work.} The necessary and sufficient condition on the reinforcement function of PS is an existing result, and the mathematical properties of monotone transformations and weighted maximum likelihood estimation are also known. The contribution of this study is to make explicit the role of preserving the maximum-credit rules, and more strongly the credit order, with respect to the objects guaranteed by the original theorem, to separate concrete policy extraction methods, and to show that necessity and sufficiency are inherited within the same scope of guarantee.

Research on the rationality of PS has been extended to reward sharing in multi-agent systems~\citep{ref02_miyazaki1999}, to Exploitation-oriented Learning (XoL)~\citep{ref24_miyazaki2010}, and to integration with deep learning~\citep{ref04_miyazaki2017}. Temporal credit assignment is also related to temporal-difference learning~\citep{ref05_sutton1988}, Q-learning~\citep{ref06_watkins1992}, and reward redistribution~\citep{ref09_arjona2019}; a recent survey~\citep{ref13_pignatelli2024} also addresses this problem. Reward-weighted regression (RWR)~\citep{ref07_peters2007,ref12_strupl2022} and advantage-weighted regression (AWR)~\citep{ref08_peng2019} address weighted policy learning, and sequence models~\citep{ref10_chen2021,ref11_brandfonbrener2022} and credit assignment in language models~\citep{ref14_parthasarathi2025} are also related. The focus of this study is not the novelty of weighted learning itself, but the conditions under which the original Rationality Theorem is inherited.

\citet{ref26_kawai2005} investigated local and global statistical rationality under roulette-wheel action selection, while \citet{ref27_matsui2008} studied expected rationality under nondeterministic, monotonically nondecreasing action selection. Whereas these studies introduce alternative rationality criteria, the present study retains the original criteria and identifies a class of policy extraction methods that inherits the necessity and sufficiency of the original rationality condition.

\citet{ref25_kodama2026} proposed Policy-Based Profit Sharing (PPS), which updates the policy directly by multiplication, and derived the necessary and sufficient condition for the suppression of ineffective rules in environments with a single type of reward. They also proposed DPPS, which approximates the PPS policy with a neural network. Building on this result on Local Rationality for an individual method, the present study addresses a general framework that does not depend on a specific update scheme and that separates credit assignment from policy extraction so as to inherit both Local Rationality and Global Rationality. The concrete correspondence with PPS is given in Section~\ref{sec:methods}. In a companion study~\citep{ref26_kodama_ojcsys}, the PPS update is reinterpreted in the log-policy space and as one step of mirror descent, and it is shown that specific order-preserving transformations of the PPS policy, such as mixing with the uniform distribution, do not reverse the conclusion of the rationality theorem on the suppression of ineffective rules. In contrast, the present paper establishes a general framework for inheriting both Local Rationality and Global Rationality from the original Rationality Theorem, including the necessity and sufficiency of the original rationality condition, across policy extraction methods satisfying Maximum-Rule-Set Preservation.

PS dates back to \citet{ref16_grefenstette1988}. Weights that decay geometrically with the distance from reward are standard in reinforcement learning in the form of discounted returns and eligibility traces~\citep{ref05_sutton1988,ref18_sutton2018}; geometric decay itself is therefore not specific to PS. What is specific to the Rationality Theorem of PS is that the relation between the decay rate and the upper bound on the number of competing effective rules guarantees the suppression of ineffective rules and the acquisition of rewardful plans. Related methods include policy gradient methods~\citep{ref17_williams1992}, GRPO~\citep{ref15_shao2024}, GRPO-$\lambda$~\citep{ref14_parthasarathi2025}, RFT-type methods~\citep{ref19_zelikman2022,ref20_gulcehre2023,ref21_yuan2023}, and reward-conditioned policies~\citep{ref22_schmidhuber2019,ref23_kumar2019}. The implications and scope of applicability of the present framework in relation to these methods are discussed primarily in Sections~\ref{sec:geometric} and~\ref{sec:discussion}.

% ===========================================================================
\section{Problem Setting and the Original Rationality Theorem}\label{sec:setting}

Let $s$ denote a sensory input, $a$ an action, $r=(s,a)$ a rule, and $R(s)$ the set of competing rules at $s$. Let $D$ be a multiset of reward-reaching episodes $\tau=(r_0,\dots,r_{T_\tau-1})$, allowing repeated occurrences of the same episode, and let $f_j$ be the reinforcement value given to a rule that is $j$ steps away from reward. The credit of a rule $r$ is defined by
\begin{equation}\label{eq:credit}
\Cr(r)=C_0(r)+\sum_{\tau\in D}\sum_{t=0}^{T_\tau-1}\Ind[r_t=r]\,f_{T_\tau-1-t}.
\end{equation}

The initial credits of competing rules are assumed to be equal. The definitions of effective and ineffective rules, the admissible environments and experiences, the positivity of the reinforcement values, and the definition of plans follow the original paper~\citep{ref01_miyazaki1994}. A learning method does not need to know this classification in advance. $L$ denotes the upper bound on the number of competing effective rules, and $W$ denotes the largest index of the reinforcement values, with index $0$ immediately before reward (so that the episode length is at most $W+1$). The original rationality condition is
\begin{equation}\label{eq:rationality}
L\sum_{j=i}^{W}f_j<f_{i-1}\qquad(i=1,\dots,W).
\end{equation}

Condition~\eqref{eq:rationality} is a strict inequality and does not allow equality. Local Rationality concerns the relation between competing effective and ineffective rules, and Global Rationality concerns the acquisition of rewardful plans. Throughout this paper, the scope of the guarantee of the original theorem is left unchanged.

The definitions, statements, and proof structure of the original Rationality Theorem are restated in Appendix~\ref{app:original}, following \citet{ref01_miyazaki1994}. See also \citet{ref24_miyazaki2010} for an earlier English exposition.

% ===========================================================================
\section{Separating Credit Assignment from Policy Extraction}\label{sec:separation}

\[
D\;\longrightarrow\;\Cr\;\longrightarrow\;\pid
\]

The first map is credit assignment by a rational reinforcement function, and the second is policy extraction based on credits.

\begin{defn}[Maximum-Rule-Set Preservation]\label{def:mrsp}
A policy extraction method is said to be maximum-rule-set preserving if, at every known sensory input $s$ (that is, every sensory input that appears in $D$),
\begin{equation}\label{eq:mrsp}
\argmax_{r\in R(s)}\Cr(r)=\argmax_{r\in R(s)}\pid(r\mid s).
\end{equation}
\end{defn}

The rationality guarantees in this paper concern greedy execution at deployment, where a rule with the highest selection probability is selected, subject to the selection conventions of the original theorem. They neither restrict the action selection method used for experience collection during learning nor extend to stochastic action selection at deployment.

\begin{defn}[Strict Credit-Order Preservation]\label{def:scop}
A policy extraction method is said to be strictly credit-order preserving if, for any competing rules $r,r'$,
\begin{equation}\label{eq:scop}
\Cr(r)>\Cr(r')\iff\pid(r\mid s)>\pid(r'\mid s).
\end{equation}
\end{defn}

Applying~\eqref{eq:scop} to both $(r,r')$ and $(r',r)$ shows that equalities, and hence weak inequalities, are also preserved; it is therefore unnecessary to state~\eqref{eq:scop} with $\ge$. Neither definition requires an explicit classification of effectiveness.

\begin{lem}\label{lem:argmax}
A strictly credit-order-preserving policy extraction method is maximum-rule-set preserving.
\end{lem}

\begin{proof}
For any $r^*\in R(s)$, $r^*$ is a maximum-credit rule if and only if $\Cr(r^*)\ge\Cr(r)$ for all $r\in R(s)$. By~\eqref{eq:scop} and the preservation of equalities, this is equivalent to $\pid(r^*\mid s)\ge\pid(r\mid s)$ for all $r\in R(s)$. Hence the two sets of maximum rules have the same elements.
\end{proof}

The converse does not hold. For example, greedy selection that chooses uniformly at random among the maximum-credit rules satisfies~\eqref{eq:mrsp}, but assigns probability $0$ to all non-maximum rules and therefore does not preserve the order among them when their credits differ.

\begin{basicthm}[Invariance of Credit-Order-Based Properties]
For a fixed environment, experience, and rule set, any logical condition defined only by comparisons and equalities between the credits of competing rules is equivalent before and after the credits are replaced by the selection probabilities of a strictly credit-order-preserving policy extraction method (Definition~\ref{def:scop}).
\end{basicthm}

\begin{proof}
Apply~\eqref{eq:scop} to both $(r,r')$ and $(r',r)$. By the trichotomy of the real numbers, $\Cr(r)=\Cr(r')$ and $\pid(r\mid s)=\pid(r'\mid s)$ are also equivalent. Hence every atomic comparison formula has the same truth value. Atomic formulas concerning the environment and the experience are not changed by the map. Agreement of truth values is preserved under negation, conjunction, and disjunction, as well as under universal and existential quantification over the same domain. The claim follows by induction on the structure of the formula.
\end{proof}

Appendices~A and~B of \citet{ref01_miyazaki1994} address the conflict structure of credit assignment and the comparison of reinforcement values, and Appendix~C of the same paper addresses the credit inequalities involved in the formation of rewardless plans. This paper does not change this credit assignment itself; it introduces a map applied to its result that preserves the maximum-credit rules.

% ===========================================================================
\section{Inheritance of Local Rationality}\label{sec:local}

\begin{defn}[Local Rationality of a Policy]\label{def:local}
Local Rationality of a policy is the property obtained from the criterion for the suppression of ineffective rules in the original theorem by replacing comparisons of credits with comparisons of selection probabilities. For the criterion based on maximum rules, it requires that no ineffective rule have the maximum selection probability, that is,
\[
\max_{e\in E(s)}\pid(e\mid s)>\max_{u\in I(s)}\pid(u\mid s)
\]
whenever both sets are nonempty, where $E(s)$ and $I(s)$ denote the sets of effective and ineffective rules in $R(s)$, respectively.
\end{defn}

\begin{thm}\label{thm:local}
Under the assumptions and the range of quantification of the original theorem on the suppression of ineffective rules, when the credit assignment~\eqref{eq:credit} is combined with a policy extraction method satisfying Definition~\ref{def:mrsp}, the necessity and sufficiency of the original rationality condition for the guarantee of Local Rationality (Definition~\ref{def:local}) are inherited. If the method also satisfies Definition~\ref{def:scop}, the outcome of any suppression criterion defined solely by comparisons and equalities between credits is preserved. Consequently, necessity and sufficiency are inherited for any such criterion for which they are established by the original theorem.
\end{thm}

\begin{proof}
Let $F(f)$ denote the statement that the reinforcement function $f$ satisfies~\eqref{eq:rationality}, let $X_L$ be the set of objects admitted by the original theorem, and let $Q_L(C;x)$ be the suppression criterion of the original theorem. The policy-side criterion $Q_L(\pi;x)$ is obtained by replacing the credits in the same comparison formulas with selection probabilities. For the criterion based on maximum rules, when both $E(s)$ and $I(s)$ are nonempty, $Q_L(\pi;x)$ holds if and only if $\argmax_{r\in R(s)}\pid(r\mid s)\subseteq E(s)$, and $Q_L(C;x)$ holds if and only if $\argmax_{r\in R(s)}\Cr(r)\subseteq E(s)$; by~\eqref{eq:mrsp}, $Q_L(C;x)\iff Q_L(\pi;x)$ for each $x\in X_L$. For a general criterion and a method satisfying Definition~\ref{def:scop}, the same equivalence follows from the Basic Theorem. Combining this with the necessity and sufficiency of the original theorem, $F(f)\iff\forall x\in X_L\,Q_L(C;x)$, we obtain $F(f)\iff\forall x\in X_L\,Q_L(\pi;x)$. In particular, if $F(f)$ is false, then $Q_L(C;x)$ is false for a counterexample $x$ of the original theorem, and $Q_L(\pi;x)$ is also false for the same $x$. The admissible range of experience sets must not be changed by the map.
\end{proof}

This does not claim that a violation of the condition causes irrationality in every environment; it means that the uniform guarantee over the same scope as the original theorem is lost. We also do not assume that, for every finite set of experiences, the accumulated credit of every effective rule exceeds that of every ineffective rule. For example, let $f_j=100(1/3)^j$, $L=2$, and a finite $W\ge1$, and suppose that two effective rules $e_1$ and $e_2$, each of which obtains reward directly, compete at the same sensory input $s$ with an ineffective rule $u$, a self-loop that returns to $s$. If the sequence $u\to e_1\to$ reward is experienced ten times and the sequence $e_2\to$ reward once, the accumulated reinforcements are $e_1=1000$, $u=1000/3$, and $e_2=100$. The maximum rule is effective, but strict separation from all effective rules does not hold.

% ===========================================================================
\section{Inheritance of Global Rationality}\label{sec:global}

A policy composed only of effective rules may still fail to obtain reward. For example, if an action $a$ that moves from sensory input $x$ to $y$ and an action $c$ that moves from $y$ to $x$ are contained in different reward-reaching experiences, combining them may form a rewardless cycle. Local Rationality alone cannot exclude this.

\begin{thm}\label{thm:global}
Under the assumptions and the range of quantification of the original theorem on rewardful-plan acquisition, if the same maximum-rule selection convention as in the original theorem is used, a maximum-rule-set-preserving policy extraction method inherits the necessary and sufficient condition for Global Rationality of the original theorem.
\end{thm}

\begin{proof}
By Definition~\ref{def:mrsp}, the sets of maximum rules coincide at every known sensory input. If the same selection convention (including the treatment of ties) is applied, the constructed plans coincide. Because the definitions of the environment and the reward are unchanged, the rewardful-plan criterion of the original theorem $Q_G(C;x)$ and the policy-side criterion $Q_G(\pi;x)$ are equivalent for each admissible object $x\in X_G$. Combining this with the necessity and sufficiency of the original theorem, $F(f)\iff\forall x\in X_G\,Q_G(C;x)$, we obtain $F(f)\iff\forall x\in X_G\,Q_G(\pi;x)$. The counterexamples of the original theorem for violated conditions are also preserved, because they construct the same plans. This is a guarantee for plans based on maximum rules; it does not guarantee that an arbitrary stochastic execution obtains reward within finite time.
\end{proof}

For inheriting Local Rationality under the criterion based on maximum rules, what matters is whether ineffective rules belong to the set of maximum rules, whereas inheriting Global Rationality also depends on which effective rules are maximal. Neither requires preserving the order among non-maximum rules, and this does not mean that a ranking of all rules based on optimality is guaranteed. An implementation that always selects, for example, the maximum-credit rule with the smallest index does not satisfy~\eqref{eq:mrsp} when there are ties, and is therefore outside the scope of Theorems~\ref{thm:local} and~\ref{thm:global}.

% ===========================================================================
\section{Concrete Policy Extraction Methods}\label{sec:methods}

\begin{thm}\label{thm:monotone}
Let $g$ be a nonnegative function that is strictly increasing on the domain of credits. If the denominator is positive and finite, the policy
\begin{equation}\label{eq:monotone}
\pid(r\mid s)=\frac{g(\Cr(r))}{\sum_{r'\in R(s)}g(\Cr(r'))}
\end{equation}
is strictly credit-order preserving, and hence maximum-rule-set preserving by Lemma~\ref{lem:argmax}.
\end{thm}

\begin{proof}
For any pair of competing rules, strict monotonicity gives $\Cr(r)>\Cr(r')\iff g(\Cr(r))>g(\Cr(r'))$. Division by a common positive denominator preserves this equivalence. Hence~\eqref{eq:scop} holds.
\end{proof}

Proportional selection corresponds to $g(c)=c$ (for nonnegative credits), and softmax selection to $g(c)=\exp(c/\beta)$ with $\beta>0$. Greedy selection with uniform tie-breaking and $\varepsilon$-greedy selection ($0\le\varepsilon<1$) with the same tie-breaking are maximum-rule-set preserving but not necessarily strictly credit-order preserving: under $\varepsilon$-greedy selection, each maximum-credit rule has probability $(1-\varepsilon)/m+\varepsilon/|R(s)|$, where $m$ is the number of maximum-credit rules, and every other rule has probability $\varepsilon/|R(s)|$. Collecting experience by proportional selection is not a necessary condition.

\emph{Correspondence with PPS~\citep{ref25_kodama2026}.} When the initial policy at each sensory input is uniform and every reinforcement factor $F_j$ is positive, accumulating the multiplicative updates of PPS makes the selection probability of each rule equal to the normalized product of the reinforcement factors applied to that rule. Hence, setting $f_j=\log F_j$, PPS coincides with softmax selection with temperature $1$ on the accumulated credit~\eqref{eq:credit} (with an initial credit common to the competing rules). For a single type of positive reward, with $F_j>1$ and the assumptions of the original theorem satisfied, the multiplicative rationality condition of \citet{ref25_kodama2026}, written in the notation of this paper as
\[
\Bigl(\prod_{j=i}^{W}F_j\Bigr)^{L}<F_{i-1}\qquad(i=1,\dots,W),
\]
coincides with condition~\eqref{eq:rationality} after taking logarithms. This places the previously reported Local Rationality of PPS within the present framework. The inheritance of Global Rationality holds under the conditions of Theorem~\ref{thm:global}. Note that it is not automatically guaranteed that the neural network approximation in DPPS satisfies Maximum-Rule-Set Preservation.

\begin{thm}\label{thm:wmle}
Suppose that an arbitrary categorical distribution can be represented independently for each sensory input, and that the credits are nonnegative with a positive sum. Then the policy that minimizes the weighted negative log-likelihood
\begin{equation}\label{eq:wnll}
\mathcal{L}(\pi)=-\sum_{s}\sum_{r\in R(s)}\Cr(r)\log\pi(r\mid s)
\end{equation}
coincides with proportional selection:
\begin{equation}\label{eq:wmle}
\pi^*(r\mid s)=\frac{\Cr(r)}{\sum_{r'\in R(s)}\Cr(r')}.
\end{equation}
\end{thm}

\begin{proof}
Let $Z_s=\sum_{r\in R(s)}\Cr(r)$ and $q_s(r)=\Cr(r)/Z_s$. The loss at sensory input $s$ can be written as $Z_s\bigl[H(q_s)+D_{\mathrm{KL}}(q_s\,\|\,\pi)\bigr]$, where $0\log0=0$ and the loss is infinite if zero probability is assigned to a rule with positive weight. The KL divergence is nonnegative and vanishes only when $\pi=q_s$. Because the distribution at each sensory input can be chosen independently,~\eqref{eq:wmle} is the minimizer over the closed probability simplex.
\end{proof}

If the initial credits are positive, the corresponding pseudo-observation loss terms are added. At a sensory input whose total credit is zero, the loss does not determine the policy, so a separate convention that preserves equalities, such as the uniform distribution, is adopted. For softmax models with finitely many parameters that cannot represent zero probabilities, the boundary solution may not be attained and may be only an infimum.

% ===========================================================================
\section{Preservation of Rationality under Function Approximation}\label{sec:approx}

\begin{thm}\label{thm:approx}
Suppose that each selection probability of an approximate policy $\hat\pi$ differs from that of the ideal policy $\pi^*$ by at most $\varepsilon$. If $\pi^*(r\mid s)-\pi^*(r'\mid s)>2\varepsilon$, then $\hat\pi(r\mid s)>\hat\pi(r'\mid s)$.
\end{thm}

\begin{proof}
Since $|\hat\pi(r\mid s)-\pi^*(r\mid s)|\le\varepsilon$ for every rule $r$, we have $\hat\pi(r\mid s)-\hat\pi(r'\mid s)\ge\pi^*(r\mid s)-\pi^*(r'\mid s)-2\varepsilon>0$. Hence the strict order is preserved.
\end{proof}

For Local Rationality, if the lower bound $\delta_{\mathrm{local}}$ on the strict probability gaps required by the suppression criterion of the original theorem is positive, then $\varepsilon<\delta_{\mathrm{local}}/2$ is a sufficient condition. For the criterion based on maximum rules, the gap between the maximum effective rule and the maximum ineffective rule is used. For Global Rationality, if the lower bound $\delta_{\mathrm{global}}$ on the probability gaps between maximum and non-maximum rules is positive, then $\varepsilon<\delta_{\mathrm{global}}/2$ ensures that the set of maximum rules of the approximate policy is a subset of that of the ideal policy. Global Rationality is preserved if every combination of maximum rules constitutes a rewardful plan. If a specific tie-breaking convention is required, its preservation is also required. The approximation-error condition is only sufficient; it does not guarantee the preservation of equalities or the inheritance of necessity.

% ===========================================================================
\section{Geometrically Decaying Reinforcement Functions and Implications for Recent Credit Assignment Methods}\label{sec:geometric}

In this section, $f_j=f_0\gamma^j$ with $f_0>0$ and $0<\gamma<1$. The decay used in discounted returns and eligibility traces takes this form.

\begin{thm}\label{thm:geometric}
For the geometrically decaying reinforcement function $f_j=f_0\gamma^j$, condition~\eqref{eq:rationality} holds for every finite $W$ if and only if
\begin{equation}\label{eq:geometric}
\gamma\le\frac{1}{L+1}.
\end{equation}
\end{thm}

Section~3.3 of \citet{ref01_miyazaki1994} uses the reinforcement decay ratio $S=1/\gamma$ and shows $S\ge L+1$ as a sufficient condition. Below, we also make the necessity for arbitrary finite $W$ explicit.

\begin{proof}
Dividing both sides of~\eqref{eq:rationality} by $f_0\gamma^{i-1}$ yields $L\sum_{k=1}^{n}\gamma^k<1$ with $n=W-i+1$. The left-hand side, $L\gamma(1-\gamma^n)/(1-\gamma)$, increases monotonically in $n$ and converges to $L\gamma/(1-\gamma)$ as $n\to\infty$. If $\gamma\le1/(L+1)$, then $L\gamma/(1-\gamma)\le1$, and the left-hand side is strictly less than $1$ for every finite $n$. If $\gamma>1/(L+1)$, then $L\gamma/(1-\gamma)>1$, and condition~\eqref{eq:rationality} is violated at $i=1$ for sufficiently large $W$.
\end{proof}

For example, the upper bounds on $\gamma$ for $L=1,2,3,10$ are $1/2$, $1/3$, $1/4$, and $1/11$, respectively. In contrast, for $\gamma=0.99$, even with $L=1$, $\sum_{j=1}^{2}\gamma^j=1.9701>1$, so condition~\eqref{eq:rationality} does not hold for $W\ge2$.

\begin{exampleun}
Suppose that, at a sensory input $s$, an effective rule $e$ that obtains reward directly competes with an ineffective rule $u$, a self-loop that returns to $s$ ($L=1$). Let $f_0=1$ and $\gamma=0.99$ (with $W\ge2$). If the sequence $u\to u\to e\to$ reward is experienced, the credits are $1$ for $e$ and $0.99+0.9801=1.9701$ for $u$. Since the initial credits are equal, $\Cr(u)>\Cr(e)$, and by Definition~\ref{def:mrsp}, $u$ has the maximum selection probability under any maximum-rule-set-preserving policy extraction method. The policy based on maximum rules repeats the self-loop at $s$ and fails to obtain reward. That is, both Local Rationality and Global Rationality are lost. In contrast, if $\gamma\le1/2$, the credit of $u$ per sequence remains below $\gamma/(1-\gamma)\ (\le1)$ regardless of the number of self-loops and does not exceed the credit $1$ of $e$.
\end{exampleun}

The value $\gamma=0.99$ is taken as a representative value: it is the value of $\lambda$ reported for GRPO-$\lambda$~\citep{ref14_parthasarathi2025} and is also commonly used as a discount rate. The conclusion does not depend on this particular value. For $L=1$, if $\gamma>1/2$, then $\gamma/(1-\gamma)>1$, so repeating the self-loop sufficiently many times (within $W$) makes the credit of $u$ exceed that of $e$, in agreement with Theorem~\ref{thm:geometric}.

Under alternative criteria, such as local and global statistical rationality under roulette-wheel action selection~\citep{ref26_kawai2005} and expected rationality~\citep{ref27_matsui2008}, milder conditions on the reinforcement function have been obtained; for example, $0<\gamma<1$ has been reported to suffice for local statistical rationality~\citep{ref26_kawai2005}. Theorem~\ref{thm:geometric} and the above counterexample concern the original criteria, which are based on the worst case, and do not contradict these results.

By Theorems~\ref{thm:local} and~\ref{thm:global}, this counterexample cannot be resolved by proportional selection, softmax selection, weighted maximum likelihood estimation, or greedy selection. In particular, the results of this section also apply to weighted maximum likelihood estimation that uses only successful sequences and decays the weight of each token as $\lambda^j$ according to its distance from reward, provided that the definitions of rules and experiences of the original theorem and Maximum-Rule-Set Preservation are satisfied.

However, GRPO-$\lambda$~\citep{ref14_parthasarathi2025} itself includes, in addition to eligibility traces, a critic-free approximation of temporal-difference errors, signed advantages normalized within a group, clipping, and KL regularization. Signed weights lie outside the premise of this paper (nonnegative credits), so the above counterexample does not directly imply that GRPO-$\lambda$ is irrational. Clarifying the conditions under which the GRPO-$\lambda$ update satisfies Definition~\ref{def:mrsp} is left for future work. Likewise, temperature sampling at inference, which is common in LLMs, is not greedy execution and therefore lies outside the scope of the guarantees of this paper. Moreover, in LLMs the set of competing rules is the entire vocabulary, whereas the definition of effective rules in the original paper is based on state transitions; how to evaluate $L$ over token sequences therefore requires separate investigation. Whether redundant repeated re-verification in LLM reasoning corresponds to a self-loop also remains a hypothesis to be tested.

\begin{thm}\label{thm:scale}
Suppose that the credits of all competing rules at sensory input $s$ are scaled by a common factor $\kappa>0$. The policy given by proportional selection does not depend on $\kappa$. In contrast, for softmax selection with a fixed temperature $\beta$, when there are two competing rules whose credits differ by $\Delta>0$, the difference between their selection probabilities is $\tanh(\kappa\Delta/(2\beta))\le\kappa\Delta/(2\beta)$.
\end{thm}

\begin{proof}
In proportional selection, both the numerator and the denominator are multiplied by $\kappa$, so the policy is invariant. In softmax selection, the selection probability of the rule with the larger credit is $1/(1+\exp(-\kappa\Delta/\beta))$, and the probability difference is $2\pi(r\mid s)-1=\tanh(\kappa\Delta/(2\beta))$. The conclusion follows from $\tanh x\le x$ for $x\ge0$.
\end{proof}

If the initial credits are zero and the same reinforcement pattern is shifted $i$ steps farther from reward, the credits are scaled by the common factor $\kappa=\gamma^i$. Under this condition, the probability gap of softmax selection with a fixed temperature shrinks on the order of $\gamma^i$, so the sufficient condition based on the uniform error in Theorem~\ref{thm:approx} becomes exponentially stricter. The ideal solutions of proportional selection and weighted maximum likelihood estimation are invariant to a common scale. However, when the policy is represented by a function approximator whose parameters are shared across sensory inputs, such as a neural network, the per-input loss weight $Z_s$ in~\eqref{eq:wnll} is also scaled down, so the approximation accuracy requires separate investigation.

% ===========================================================================
\section{Discussion}\label{sec:discussion}

The generalization in this paper is based on separating credit assignment from policy extraction, and its guarantees have the following scope. The method of collecting experience is not specified, but this paper does not guarantee that the experiences covered by the original theorem are actually obtained. Rationality differs from optimality and does not guarantee the optimization of the amount of reward or of the number of actions required to obtain reward. History-dependent policies and methods that use negative weights are outside the scope of the present framework. Decision Transformer (DT) outputs actions conditioned on a target return; as it stands, it is not a map from credits to policies and therefore does not necessarily satisfy the applicability conditions of the present framework. For GRPO-type methods, the implications in Section~\ref{sec:geometric} concern only the geometrically decaying credit assignment component; the entire update, including signed advantages, is outside the scope of the present theorems.

\section{Conclusion}\label{sec:conclusion}

We introduced Maximum-Rule-Set Preservation and its stronger form, Strict Credit-Order Preservation, and identified policy extraction methods that inherit the local and global guarantees of the original Rationality Theorem. We placed proportional selection, softmax selection, weighted maximum likelihood estimation, and greedy selection in a unified framework and gave sufficient conditions under function approximation. This study positions the Rationality Theorem as a theory of credit assignment that is not limited to a specific policy extraction method. In addition, for geometrically decaying reinforcement functions, we made the rationality condition explicit as a relation between the decay rate and the number of competing rules, and presented a counterexample for nonnegative credit assignment with $\gamma=0.99$ as well as differences in the required approximation accuracy among policy extraction methods.

As future work, we will extend the framework to history-dependent policies and to methods that use negative weights, examine the definition of competing rules for Decision Transformer conditioned on histories and target returns, and clarify the conditions under which signed advantages and policy updates in GRPO and GRPO-$\lambda$ satisfy Maximum-Rule-Set Preservation. In none of these cases do we claim that the theorems of this paper apply unconditionally.

% ---------------------------------------------------------------------------
\acks{This work was supported by JSPS KAKENHI Grant Number JP25K15252.}

% ===========================================================================
\appendix
\section{Restatement of the Original Rationality Theorem}\label{app:original}
\setcounter{equation}{0}
\renewcommand{\theequation}{A.\arabic{equation}}

The following restatement follows Sections~2--4 and Appendices~A--C of \citet{ref01_miyazaki1994}. The arguments are presented in the notation of this paper. Where \citet{ref01_miyazaki1994} gives an argument for $L=1$ and omits the straightforward extension to general $L$, we state the reason why the extension holds. An earlier English exposition is given by \citet{ref24_miyazaki2010}.

\subsection{Setting and Terminology}\label{app:setting}

A rule $r=(s,a)$ associates an observed sensory input $s$ with an action $a$. Several successor inputs may be possible for a rule. An episode starts at initialization or immediately after the previous reward and ends at the next reward. Each occurrence of a rule contributes $f_j$ to that rule, where $j$ counts backward from reward (see~\eqref{eq:credit}). $L$ denotes the maximum number of effective rules competing at a sensory input. $W$ denotes the largest index of the reinforcement values, with $j=0$ immediately before reward; $W$ may be any finite value.

For example, an episode containing $(x,a)$, $(y,a)$, $(z,b)$, $(x,a)$, $(y,b)$ has a detour sequence consisting of $(y,a)$, $(z,b)$, $(x,a)$ at positions 2--4. Formally, if the same input is visited at positions $t<t'$ with different actions, positions $t,\dots,t'-1$ form a detour sequence; in the example, $y$ is visited at positions 2 and 5 with actions $a$ and $b$. A rule is ineffective if all of its occurrences in the accumulated experience belong to detour sequences; otherwise it is effective. A recurrent rule leaves the sensory input unchanged. For credit comparisons, the present paper uses equal initial credits.

The global result concerns environments that admit indefinite interaction and in which inputs are mutually reachable by appropriate actions. A plan selects at most one effective rule for each input and admits indefinite execution. A rewardful plan has a nonzero expected reward per action. Maximizing that expectation is a separate objective.

\subsection{Original Lemma 1: Worst-Case Conflict Structure}\label{app:lemma1}

The difficulty of suppression is ordered by inclusion of the sets of reinforcement functions that achieve it. The original proof compares the number $c$ of available rules with the number $b$ of possible transition branches at an input. Its explicit enumeration assumes $L=1$ (Appendix~A and Fig.~14 of \citet{ref01_miyazaki1994}).

\begin{itemize}
\item $b=1$: $c=1$, so there is no competition.
\item $b=2$: $c=1$ is again trivial. For $c=2$, a recurrent ineffective rule can occur more frequently before an effective selection than a nonrecurrent alternative.
\item $b=3$: $c=1$ is trivial; $c=2$ reduces to the preceding comparison; $c=3$ distributes ineffective selections between two competing ineffective rules. Concentrating them in one recurrent rule gives the worst case in the original argument.
\end{itemize}

The original lemma concludes that the worst-case conflict structure consists of $L$ effective rules and a single recurrent ineffective rule. For $L>1$, the worst case is the one in which the recurrent ineffective rule is selected repeatedly and the effective rules $e_1,e_2,\dots,e_L$ are then selected in turn, one in each episode. The ineffective rule then accumulates reinforcement from all $L$ episodes, whereas each effective rule receives reinforcement from only one episode; this case therefore maximizes the credit of the ineffective rule relative to every effective rule. A condition that guarantees suppression in this case therefore guarantees it in general, and the formal extension of the enumeration is omitted, as in \citet{ref01_miyazaki1994}.

\subsection{Original Lemma 2: Reinforcement Inequality}\label{app:lemma2}

For $L=1$, Appendix~B of \citet{ref01_miyazaki1994} places the effective selection at distance $N$ from reward. In the worst-case episode, the recurrent ineffective rule is used at every preceding position up to $W$. The respective increments are $f_N$ and
\begin{equation}\label{eq:A1}
U_N=\sum_{j=N+1}^{W}f_j.
\end{equation}

Suppression in this construction requires $U_N<f_N$ for $N=0,\dots,W-1$. For general $L$, the worst-case conflict structure of Appendix~\ref{app:lemma1} gives $LU_N<f_N$, which is condition~\eqref{eq:rationality} with $i=N+1$.

Conversely, the worst-case conflict structure of Appendix~\ref{app:lemma1} is realizable, which gives necessity. Consider $L$ reward-reaching episodes, each consisting of $W-N$ occurrences of the same self-loop at an input $s$, followed by a distinct effective exit $e_k$ ($k=1,\dots,L$) at distance $N$ from reward and $N$ further actions along a path that revisits neither $s$ nor any other input. Each exit then lies outside every detour sequence, whereas each occurrence of the self-loop lies within a detour sequence. With equal initial credits, each exit receives $f_N$ and the self-loop receives $LU_N$. If $LU_N<f_N$ fails, the self-loop is at least tied for the maximum credit, and suppression fails. Since this holds for each $N=0,\dots,W-1$, condition~\eqref{eq:rationality} is necessary as well as sufficient.

\subsection{Original Theorem 1: Suppression of Ineffective Rules}\label{app:theorem1}

Combining original Lemmas~1 and~2 gives condition~\eqref{eq:rationality} as the necessary and sufficient condition for suppression in the original setting. Here, suppression means that an ineffective rule is excluded from the maximum-credit choices when it competes with effective rules. The strict inequality excludes ties. The guarantee is not an optimality claim.

\subsection{Original Lemma 3: Exclusion of Rewardless Plans}\label{app:lemma3}

Appendix~C of \citet{ref01_miyazaki1994} presents a loop with two exit inputs $x$ and $y$ ($L=2$; Fig.~15 of that paper). Let $B_x$ and $B_y$ be the accumulated increments of the respective inward rules, and $E_x$ and $E_y$ those of their competing outward rules. The original proof requires the inward rules to dominate the exits:
\begin{equation}\label{eq:A2}
E_x<B_x,\qquad E_y<B_y.
\end{equation}

The proof then invokes the suppression condition to compare episodes containing inward and outward selections at the same input. An inward selection reinforced in such a comparison cannot dominate its outward competitor. The argument therefore considers episodes that leave by the other exit, which gives the following inequalities in the illustrated case (equations (10)--(11) of the original paper):
\begin{equation}\label{eq:A3}
E_y>B_x+B_y,\qquad E_x>B_x+B_y.
\end{equation}

Adding the inequalities in~\eqref{eq:A2} and in~\eqref{eq:A3} gives
\begin{equation}\label{eq:A4}
B_x+B_y>E_x+E_y>2(B_x+B_y).
\end{equation}

Positive increments make this impossible. The contradiction persists if~\eqref{eq:A2} is weakened to $E_x\le B_x$ and $E_y\le B_y$, so the conclusion does not depend on the tie-breaking convention. Other loop structures are treated analogously, as noted in \citet{ref01_miyazaki1994}.

\subsection{Original Theorem 2: Acquisition of Rewardful Plans}\label{app:theorem2}

Section~4.2 of \citet{ref01_miyazaki1994} derives necessity from suppression, since a plan consists of effective rules, and sufficiency from Lemma~3. Thus condition~\eqref{eq:rationality} is the original necessary and sufficient condition for the acquisition of rewardful plans. In the present paper, the preservation of the sets of maximum rules and the use of identical selection conventions transfer the original guarantee without changing its scope. This appendix does not establish additional guarantees for experience coverage, stochastic execution, or ties beyond the original setting.

\vskip 0.2in
\bibliography{references}

\end{document}